\documentclass[11pt]{article}
\usepackage[preprint]{acl}

\usepackage{times}
\usepackage{latexsym}
\usepackage[T1]{fontenc}
\usepackage[utf8]{inputenc}
\usepackage{microtype}
\usepackage{amsmath,amssymb}
\usepackage{booktabs}
\usepackage{xcolor}
\usepackage{multirow}
\usepackage{graphicx}
\usepackage{adjustbox}
\usepackage{placeins}
\definecolor{IncorrectRed}{HTML}{C62828}
\definecolor{CorrectGreen}{HTML}{2E7D32}
\usepackage{tipa}
\DeclareUnicodeCharacter{025B}{\textepsilon}

\title{ReCAT: Recalibrating LLM Confidence on African-Language Tasks}

\author{%
\begin{tabular}{@{}c@{}}
\normalsize\bfseries Bonaventure F. P. Dossou$^{1,2,3,4}$,
Fréjus Laleye$^{1,5}$, Mame Diarra Toure$^{1,3}$ \\[3pt]
\small\normalfont
$^1$\raisebox{\dimexpr-0.5\height+0.5ex\relax}{%
    \includegraphics[height=4em]{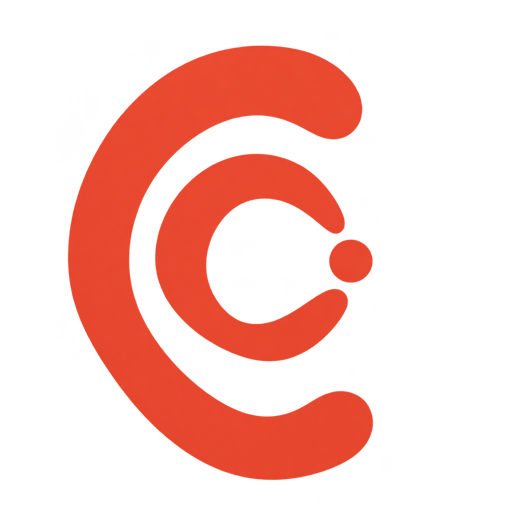}%
}\hspace{-2.5pt}\href{https://lamenlabs.com/}{Lámɛn Labs} \\
\small\normalfont $^2$ServiceNow AI Research, $^3$McGill University, $^4$Mila Quebec AI Institute \\
\small\normalfont $^5$Opscidia\\
\end{tabular}%
}

\begin{document}
\maketitle

\begin{abstract}
Large language models (LLMs) often exhibit high confidence in incorrect answers, highlighting the need for reliable confidence estimation, particularly across diverse tasks and underrepresented languages. We introduce \textsc{ReCAT} (Recalibrating LLM Confidence on African-Language Tasks), a Bayesian framework that jointly models token-level confidence signals, self-evaluation, task identity, and answer length to estimate answer correctness and quantify epistemic uncertainty. Through an extensive evaluation across eight LLM checkpoints, 13 NLP tasks, and 65 language codes on AfroBench, \textsc{ReCAT} consistently outperforms individual confidence signals in correctness ranking, reduces Brier scores by 60.3\% to 92.2\% relative to self-evaluation, and preferentially attenuates confidence in incorrect answers. Leave-one-language-out experiments demonstrate strong cross-lingual calibration transfer, achieving a 78.4\% reduction in macro-average expected calibration error relative to self-evaluation without target-language calibration labels. This robustness extends to the joint exclusion of seven overlapping linguistic groups, with additional mean absolute changes of only 0.0021 to 0.0092 across four evaluation metrics. Furthermore, posterior epistemic uncertainty increases in 97.7\% of checkpoint-language pairs following language exclusion, demonstrating its sensitivity to missing calibration evidence. By jointly addressing confidence recalibration, cross-lingual transfer, and epistemic uncertainty, \textsc{ReCAT} provides a principled framework for improving and characterizing the reliability of LLM predictions across African-language tasks.
\end{abstract}

\section{Introduction}
\label{sec:introduction}
Large language models (LLMs) can produce incorrect answers with high confidence. Output probabilities, predictive entropy, self-evaluation, and agreement across generations do not necessarily reflect correctness \citep{geng2024survey,mahaut2024factual}, and their reliability may vary across tasks, languages, and models. In particular, a high probability assigned to a generated sequence may reflect linguistic plausibility rather than factual or task-specific accuracy. Reliable confidence estimation is therefore concerned not only with ordering answers by their likelihood of being correct, but also with assigning probabilities that reflect empirical correctness. This challenge is particularly relevant for African languages, where linguistic diversity and limited annotated resources complicate language-specific calibration. Confidence evidence also differs between tasks: a classification label reflects one decoding step, whereas a translation draws on many. These differences motivate a shared calibration model accounting for task and answer length. We investigate this using AfroBench \citep{ojo2025afrobench}, which covers 15 tasks, 22 datasets, and 64 African languages.

Cross-lingual calibration raises a further question: can evidence from other languages support reliable correctness estimates when target-language labels are unavailable? Excluding a single language may still leave calibration examples from closely related languages, motivating evaluation under broader linguistic-group exclusion. Moreover, similar predictive confidence scores may conceal different levels of uncertainty about the fitted correctness mapping. We therefore distinguish the transfer of correctness probabilities from posterior uncertainty about those probabilities and its potential utility for selective prediction.

We introduce \textsc{ReCAT}, a Bayesian method for estimating the probability that an LLM's answer is correct. The posterior predictive mean provides an adjusted correctness probability for the answer already generated, without modifying the underlying LLM. Our contributions are threefold:
\begin{itemize}
\setlength{\itemsep}{1pt}
\setlength{\parsep}{0pt}
\item \textbf{Unified confidence recalibration:} we combine four confidence signals in a shared Bayesian model with regularized task-specific adjustments and answer-length effects. We evaluate correctness ranking, probability error, and confidence adjustment for initially high-confidence answers.
\item \textbf{Cross-lingual calibration transfer:} across eight checkpoints, 13 NLP tasks, and 65 language codes on AfroBench, we assess both the stability of recalibration under language and linguistic-group exclusion and its advantage over individual confidence signals.
\item \textbf{Epistemic uncertainty and selective prediction:} we investigate whether posterior uncertainty responds to missing target-language calibration evidence and whether incorporating it into a conservative reliability score improves selective prediction.
\end{itemize}

\section{Related Work}
\label{sec:related}
Token probabilities, entropy, and sequence likelihood characterize predictive distributions rather than answer correctness \citep{geng2024survey,mahaut2024factual}. Self-evaluation estimates quantities such as $P(\mathrm{True})$ and $P(\mathrm{IK})$ \citep{kadavath2022language}. SelfCheckGPT \citep{manakul2023selfcheckgpt} uses response consistency, while semantic entropy measures uncertainty over semantically equivalent generations \citep{farquhar2024semantic}. Neither consistency nor confidence guarantees correctness: models may repeatedly generate incorrect answers or express unjustified confidence in their own predictions. These approaches provide complementary evidence, motivating a learned mapping from multiple signals to answer correctness. Internal representations can provide additional reliability evidence \citep{azaria2023internal,mahaut2024factual}. Recent work investigates multilingual calibration and cross-lingual confidence transfer \citep{zhou2026beyond,kyriakou2026shared}, although representation-based methods can introduce architectural dependencies. Our approach instead combines output-level signals through a common feature specification, fitting a separate calibration model for each checkpoint. We examine transfer within each checkpoint under both individual-language and linguistic-group exclusion.

Bayesian calibration integrates predictions over uncertain correctness mappings rather than relying on a single fitted mapping. Related uncertainty approaches include Monte Carlo dropout \citep{gal2016dropout}, deep ensembles \citep{lakshminarayanan2017simple}, and mutual information \citep{houlsby2011bayesian}. Deep ensembles provide predictive diversity without requiring explicit Bayesian posterior inference, while mutual information characterizes disagreement associated with uncertain model parameters. RankBALD and BatchRankBALD align Bayesian information measures with model-ranking objectives \citep{dossou2026rankbald,dossou2026batchrankbald}. In contrast, \textsc{ReCAT} estimates individual answer correctness using shared confidence effects, task-specific adjustments, and answer length. Posterior averaging provides a correctness probability, while epistemic mutual information characterizes uncertainty about the fitted mapping. We separately evaluate whether this uncertainty improves selective prediction, rather than assuming that posterior disagreement is itself evidence of answer error.

\begingroup
\setlength{\abovedisplayskip}{5pt plus 1pt minus 1pt}
\setlength{\belowdisplayskip}{5pt plus 1pt minus 1pt}
\setlength{\abovedisplayshortskip}{3pt plus 1pt minus 1pt}
\setlength{\belowdisplayshortskip}{3pt plus 1pt minus 1pt}
\setlength{\jot}{2pt}
\allowdisplaybreaks[4]
\section{Proposed Method}
\label{sec:approach}
\textsc{ReCAT} estimates answer correctness using a length-aware Bayesian model. Given an input $x$, a pretrained LLM $M$ produces a prediction $\hat y=(\hat y_1,\ldots,\hat y_L)$ by greedy decoding, where $L$ is the number of generated tokens before the end-of-sequence token. Let $z\in\{0,1\}$ indicate whether the prediction is correct according to a predefined evaluation criterion. We estimate the probability that the generated answer is correct using confidence evidence, task identity, and answer length. The underlying LLM parameters remain fixed.

\paragraph{Confidence evidence:} We represent each prediction using length-normalized sequence log-likelihood, mean token-level predictive entropy, minimum generated-token probability, and self-evaluated correctness probability. Let $p_t(v)=p_M(v\mid x,\hat y_{<t})$ denote the next-token distribution at generation step $t$, and let $\mathcal V_M$ denote the model vocabulary. For $L>0$, we define
\begin{align*}
\ell_{\mathrm{seq}}
&=\frac{1}{L}\sum_{t=1}^{L}\log p_t(\hat y_t),\\
\bar H_{\mathrm{token}}
&=\frac{1}{L}\sum_{t=1}^{L}H(p_t),\\
p_{\min}
&=\min_{1\leq t\leq L}p_t(\hat y_t),
\end{align*}
where $H(p_t)=-\sum_{v\in\mathcal V_M}p_t(v)\log p_t(v)$ denotes the entropy of the next-token distribution. For an empty answer ($L=0$), we compute the three token-level signals using only the end-of-sequence token, while retaining $L=0$ for the answer-length feature. For self-evaluated confidence, we condition the model on a verification prompt $r(x,\hat y)$ containing the original input and its generated answer. The prompt requests a binary judgment of whether the answer is correct. Let $a_T$ and $a_F$ denote the conditional log-likelihoods of the responses \texttt{True} and \texttt{False}, respectively. We define
\begin{equation*}
p_{\mathrm{true}}
=\frac{\exp(a_T)}
{\exp(a_T)+\exp(a_F)}
\end{equation*}
This normalization defines a probability over the two candidate verification responses rather than over the model's full output space. We also denote this self-evaluated correctness probability by $P(\mathrm{True})$.

The resulting confidence representation is $\mathbf{s}(x,\hat y,M)=(\ell_{\mathrm{seq}},\bar H_{\mathrm{token}},p_{\min},p_{\mathrm{true}})^\top\in\mathbb R^4$. All four signals are computed independently of the reference answer. We standardize the four signals using means and standard deviations computed from the calibration data, and clip each standardized value to $[-5,5]$. We write $\mathbf u=(u_1,\ldots,u_4)$, where $u_j$ is the $j$th standardized and clipped signal in the order shown above. The index $g$ identifies the task, and $v$ is the standardized and clipped value of $\log(1+L)$, where $L$ is the length of the answer in generated tokens. We write $\mathbf f=(\mathbf u,g,v)$ for the inputs to the estimator.

\paragraph{Bayesian correctness model:} We model response correctness using Bayesian logistic regression. The conditional probability of correctness is
\begin{equation*}
p_\theta(z=1\mid\mathbf f)
=\sigma(\eta_\theta(\mathbf f)),
\end{equation*}
where $\sigma(a)=(1+\exp(-a))^{-1}$ denotes the logistic sigmoid function. The logit is
\begin{align*}
\eta_\theta(\mathbf f)
&=\underbrace{\alpha+\sum_{j=1}^4(\beta_j u_j+\gamma_j u_j^2)}
_{\text{Shared confidence effects}}\\
&\quad+\underbrace{a_g+\sum_{j=1}^4 b_{gj}u_j}
_{\text{Task-specific adjustments}}\\
&\quad+\underbrace{\beta_L v+\sum_{j=1}^4 d_j v u_j}
_{\text{Answer-length effects}}
\end{align*}
The parameter vector $\theta$ contains all the coefficients in the logit. The shared intercept is $\alpha$, and $\beta_j$ and $\gamma_j$ are the shared coefficients for the signal $u_j$ and its square $u_j^2$, respectively. For task $g$, $a_g$ is the adjustment to the intercept and $b_{gj}$ is the adjustment to the linear coefficient of signal $j$.

The coefficient $\beta_L$ multiplies the length feature $v$. The product $v u_j$ represents the interaction between the standardized, log-transformed answer length and the standardized confidence signal $j$, using the clipped values of both features. Its coefficient $d_j$ controls how the linear coefficient of signal $j$ changes with answer length. The resulting linear coefficient of $u_j$ is $\beta_j+b_{gj}+d_jv$.

We place independent zero-mean Gaussian priors on all coefficients, with standard deviation $\lambda$ for $\alpha$, $\beta_j$, and $\beta_L$, and $\lambda/2$ for $\gamma_j$, $a_g$, $b_{gj}$, and $d_j$. The narrower priors shrink these terms toward zero. We use $\lambda=1$ in our experiments.

\paragraph{Posterior inference:} Given labeled calibration data $\mathcal D=\{(\mathbf f_i,z_i)\}_{i=1}^{N}$, we model correctness labels as conditionally independent Bernoulli observations with probabilities $\pi_i=p_\theta(z=1\mid\mathbf f_i)$. The likelihood and posterior are
\begin{align*}
p(\mathcal D\mid\theta)
&=\prod_{i=1}^{N}\pi_i^{z_i}(1-\pi_i)^{1-z_i},\\
p(\theta\mid\mathcal D)
&=\frac{p(\mathcal D\mid\theta)p(\theta)}
{p(\mathcal D)}
\end{align*}
Since Bayesian logistic regression does not admit a closed-form posterior, we employ a Laplace approximation around the posterior mode \citep{bishop2006pattern},
\begin{equation*}
q(\theta)=\mathcal N(\hat\theta,A^{-1}),
\end{equation*}
where $\hat\theta=\arg\max_\theta p(\theta\mid\mathcal D)$ and $A$ denotes the Hessian of the negative log posterior at $\hat\theta$,
\begin{equation*}
A=-\nabla_\theta^2\log p(\theta\mid\mathcal D)
\big|_{\theta=\hat\theta}
\end{equation*}

\paragraph{Bayesian confidence estimation:} \textsc{ReCAT} uses the posterior predictive mean as the adjusted confidence for the original answer,
\begin{equation}
\boxed{\bar p(\mathbf f)=\mathbb E_{\theta\sim q}
[p_\theta(z=1\mid\mathbf f)]}
\label{eq:proposed}
\end{equation}
Let $\boldsymbol\phi(\mathbf f)$ denote the expanded feature vector containing the intercept and all shared, task-specific, and answer-length terms, so that $\eta_\theta(\mathbf f)=\boldsymbol\phi(\mathbf f)^\top\theta$. Under $q$, the induced logit distribution is
\begin{equation*}
\eta_\theta(\mathbf f)\sim\mathcal N(\mu_{\mathbf f},s_{\mathbf f}^2),
\end{equation*}
where $\mu_{\mathbf f}=\boldsymbol\phi(\mathbf f)^\top\hat\theta$ and
$s_{\mathbf f}^2=\boldsymbol\phi(\mathbf f)^\top A^{-1}\boldsymbol\phi(\mathbf f)$.
Using $K=2048$ Monte Carlo draws, we approximate
\begin{equation*}
\bar p(\mathbf f)\approx
\frac{1}{K}\sum_{k=1}^{K}\sigma\big(\eta^{(k)}(\mathbf f)\big)
\end{equation*}
The estimated probability that the original answer is incorrect is $1-\bar p(\mathbf f)$. The generated answer remains fixed across the confidence comparisons.

\paragraph{Epistemic uncertainty:} The posterior also quantifies uncertainty about the correctness mapping. Writing $h(p)=-p\log p-(1-p)\log(1-p)$ for binary entropy, we estimate epistemic mutual information in nats as
\begin{align*}
I_{\mathrm{epi}}(\mathbf f)&=h(\bar p(\mathbf f))\\
&\quad-\mathbb E_{\theta\sim q}[h(p_\theta(z=1\mid\mathbf f))]
\end{align*}
Unlike token entropy, this quantity measures uncertainty about the fitted correctness estimator, not the frozen LLM's output distribution. We estimate both expectations using the same antithetic Gaussian draws and clip numerically negative MI estimates to zero.

\paragraph{Conservative posterior reliability:} We additionally consider the score
\begin{equation}
s_{\mathrm{MI}}(\mathbf f;\delta)=
\max\left\{0,\bar p(\mathbf f)-
\sqrt{\frac{I_{\mathrm{epi}}(\mathbf f)}{2\delta}}\right\},
\label{eq:mi-reliability}
\end{equation}
where $0<\delta<1$. Writing $P=p_\theta(z=1\mid\mathbf f)$, the mutual information equals the expected KL divergence between $\operatorname{Bern}(P)$ and $\operatorname{Bern}(\bar p)$. Pinsker's inequality gives $I_{\mathrm{epi}}\geq 2\mathbb E_q[(P-\bar p)^2]$. Applying Markov's inequality to the squared deviation yields
\begin{equation*}
\Pr_q(P\geq s_{\mathrm{MI}})\geq 1-\delta
\end{equation*}
This bound holds for exact expectations under the approximate posterior (with the zero-MI case following from zero variance). Its Monte Carlo implementation approximates the bound; it does not guarantee empirical correctness. The posterior mean remains the primary confidence score.

\section{Experimental Setup}
\label{sec:experiments}

\paragraph{Benchmark and evaluation data:} We use AfroBench \citep{ojo2025afrobench}, considering 13 of its 15 NLP tasks, excluding named entity recognition and part-of-speech tagging. The selected tasks span classification, natural language inference, question answering, reasoning, translation, summarization, and other language understanding and generation settings. We use one greedy, zero-shot response per prompt from each frozen checkpoint: Gemma 1.1 7B Instruct, Llama 2 7B Chat, Llama 3 8B Instruct, LLaMAX3 8B, Llama 3.1 8B, AfroLlama V1, Gemma 2 9B, and Aya-101.

\paragraph{Correctness criteria:} Classification and multiple-choice tasks use normalized reference matching, AfriQA uses normalized span exact match, and mathematical reasoning uses exact numerical match. Under the repository's default evaluation configuration, translation and diacritics restoration require sentence chrF scores of at least 50 and 90, respectively, on a 0-100 scale. Summarization requires a Unicode-aware ROUGE-L F1 score of at least 0.30. For these three generation tasks, the highest score across available references determines the binary correctness label.

\paragraph{Data partitioning:} Each checkpoint uses 40,328 calibration and 28,305 held-out validation cases, with languages shared across partitions. Published train/development/test splits supply calibration/validation/test when available; development supplies calibration when only development and test exist, and test when no published test exists. For train-only data, seeded group-aware hashing targets 65/15/20\% splits. Related examples crossing partitions are assigned by priority: test, validation, calibration. We use seed 42 and cap calibration and validation at 200 cases each per dataset configuration.

\paragraph{Baselines:} We compare \textsc{ReCAT} with four standard signals from the same generated answers. These are the length-normalized sequence likelihood score $\exp(\ell_{\mathrm{seq}})$, entropy-based confidence expressed as $\exp(-\bar H_{\mathrm{token}})$, minimum generated-token probability $p_{\min}$, and the model's self-evaluated correctness probability $P(\mathrm{True})$. All scores lie in $[0,1]$, with higher values indicating greater confidence. The three token-based baselines are confidence scores on this scale and are not necessarily calibrated probabilities of answer correctness.

\paragraph{Evaluation metrics:} We evaluate correctness ranking using AUROC \citep{fawcett2006introduction} and AURC \citep{geifman2017selective} on the full validation set for each checkpoint. For probability estimation, we report Brier scores \citep{brier1950verification} for $P(\mathrm{True})$ and \textsc{ReCAT}, weighting all validation answers equally, and additionally compute expected calibration error (ECE) \citep{guo2017calibration} with ten equal-width confidence bins on $[0,1]$ in the cross-lingual analysis. Higher AUROC and lower AURC, Brier score, and ECE are better.

For each threshold $\tau\in\{0.50,0.80,0.95\}$, we select validation answers with an original $P(\mathrm{True})\geq\tau$. Every method scores the same set of answers at each threshold. For incorrect and correct answers separately, we report the mean score, its drop from the original mean $P(\mathrm{True})$ in percentage points, and the number of answers whose score falls below $\tau$.

\paragraph{Cross-lingual transfer protocol:} To assess whether calibration transfers to a target language without labeled calibration examples from that language, we compare two settings for each checkpoint and target language. Full uses the original multilingual calibration partition, whereas Zero refits \textsc{ReCAT} after excluding calibration examples with the target language code (leave-one-language-out). Both settings score the same held-out target-language validation answers. The underlying LLM and generated answers remain fixed; Zero refers to the calibration setting, not to whether the LLM encountered the language during pretraining. The four baseline scores do not depend on the fitted calibration model and are consequently identical across settings. We retain all 65 observed language codes, including non-African comparison languages. We additionally consider Zero-Cluster, which excludes all calibration examples belonging to a specified linguistic group and evaluates each constituent language separately. Following the linguistic classification in Table~1 of \citet{nllb2022}, we consider seven groups: Kwa (Akan and Gbe), Arabic, Manding, Nguni, Sotho-Tswana, Rwanda-Rundi, and Bantu. These groups cover 35 of the 65 language codes; the three narrower Bantu groups are also evaluated separately. Each group requires one refit per checkpoint, yielding 56 additional fits and 344 checkpoint-group-language observations. We compare Zero-Cluster with Full and with the corresponding Zero (single-code exclusion) on identical validation answers. Group-level aggregates weight valid checkpoint-group-language observations equally, so languages belonging to multiple groups contribute more than once.

For metric $m$, let $s_m=1$ for AUROC and $s_m=-1$ for AURC, Brier score, and ECE. We define transfer improvement as $\Delta_m=s_m(m_Z-m_F)$, and zero-shot advantage as $G_m=s_m(m_Z-b_m)$, where $b_m$ is the best available baseline score for the same checkpoint, language and metric (maximum AUROC or minimum AURC/Brier/ECE). Positive values indicate improvement or advantage, respectively. We summarize valid checkpoint-language pairs with equal weight, excluding undefined metrics. We report median signed differences, mean absolute transfer gaps and strict baseline win rates. A descriptive band of $|\Delta_m|\leq0.005$ illustrates the magnitude of changes; it is not a statistical equivalence margin.

\paragraph{Epistemic uncertainty evaluation:} For each checkpoint-language pair, we compare mean answer-level $I_{\mathrm{epi}}$ under Full and Zero on the same validation answers. We report relative changes with respect to Full and examine their association with the number of removed calibration examples. We use $\delta=0.1$, $K=2048$ antithetic draws, $\lambda=1$, and seed 42. Separately, we compare posterior-mean ranking with conservative posterior reliability ranking (Equation~\ref{eq:mi-reliability}) using AURC and retained-answer error at 25, 50, 75, 90 and 100\% coverage. Reductions are defined as the posterior-mean ranking metric minus the conservative posterior reliability ranking metric, so positive values favor the latter. Aggregates weight checkpoint-language pairs equally.
\par\endgroup

\section{Results}
\label{sec:results}

\paragraph{Ranking performance:} Table~\ref{tab:ranking-performance} shows that \textsc{ReCAT} consistently improves correctness ranking across all evaluated checkpoints. Minimum token probability is the strongest individual signal for seven checkpoints, whereas mean token entropy performs best for Gemma 2. Self-evaluation also varies considerably in its ability to distinguish correct from incorrect answers. The joint confidence mapping in \textsc{ReCAT} provides a more effective ordering than any individual signal, while the consistent reduction in AURC indicates lower average selective prediction risk across coverage levels.

\begin{table*}[!t]
\centering
\footnotesize
\setlength{\tabcolsep}{2pt}
\renewcommand{\arraystretch}{0.94}
\resizebox{\textwidth}{!}{%
\begin{tabular}{@{}lrrrrrrrrrrrrrrrr@{}}
\toprule
& \multicolumn{2}{c}{Gemma 1.1 7B} & \multicolumn{2}{c}{Llama 2 7B} & \multicolumn{2}{c}{Llama 3 8B} & \multicolumn{2}{c}{LLaMAX3 8B} & \multicolumn{2}{c}{Llama 3.1 8B} & \multicolumn{2}{c}{AfroLlama V1} & \multicolumn{2}{c}{Gemma 2 9B} & \multicolumn{2}{c}{Aya-101} \\
\cmidrule(lr){2-3}\cmidrule(lr){4-5}\cmidrule(lr){6-7}\cmidrule(lr){8-9}\cmidrule(lr){10-11}\cmidrule(lr){12-13}\cmidrule(lr){14-15}\cmidrule(lr){16-17}
Method & AUROC & AURC & AUROC & AURC & AUROC & AURC & AUROC & AURC & AUROC & AURC & AUROC & AURC & AUROC & AURC & AUROC & AURC \\
\midrule
Sequence likelihood & 0.7928 & 0.6612 & 0.6707 & 0.8356 & 0.6437 & 0.6806 & 0.6201 & 0.7140 & 0.7226 & 0.5718 & 0.7619 & 0.7469 & 0.7863 & 0.5083 & 0.6545 & 0.4960 \\
Mean token entropy & 0.7918 & 0.6624 & 0.6754 & 0.8459 & 0.7024 & 0.6586 & 0.5985 & 0.7416 & 0.7382 & 0.5653 & 0.6860 & 0.7917 & 0.8012 & 0.4999 & 0.6689 & 0.4860 \\
Minimum token probability & 0.8231 & 0.6532 & 0.8125 & 0.7858 & 0.8207 & 0.5828 & 0.7975 & 0.5754 & 0.8238 & 0.5215 & 0.8550 & 0.6855 & 0.7887 & 0.5151 & 0.7513 & 0.4467 \\
$P(\mathrm{True})$ & 0.4808 & 0.8354 & 0.6757 & 0.8602 & 0.7737 & 0.5926 & 0.7751 & 0.5947 & 0.7511 & 0.5767 & 0.5248 & 0.8556 & 0.7050 & 0.5514 & 0.4278 & 0.6635 \\
\textsc{ReCAT} & \textbf{0.8701} & \textbf{0.6246} & \textbf{0.9472} & \textbf{0.7293} & \textbf{0.8834} & \textbf{0.5363} & \textbf{0.8741} & \textbf{0.5260} & \textbf{0.8748} & \textbf{0.4791} & \textbf{0.8972} & \textbf{0.6497} & \textbf{0.8742} & \textbf{0.4402} & \textbf{0.8542} & \textbf{0.3677} \\
\bottomrule
\end{tabular}%
}
\caption{Ranking performance on all 28,305 held-out AfroBench validation answers per checkpoint. Higher AUROC and lower AURC are better. Bold indicates the best value in each column.}
\label{tab:ranking-performance}
\end{table*}

\begin{figure*}[!t]
\centering
\includegraphics[width=\textwidth]{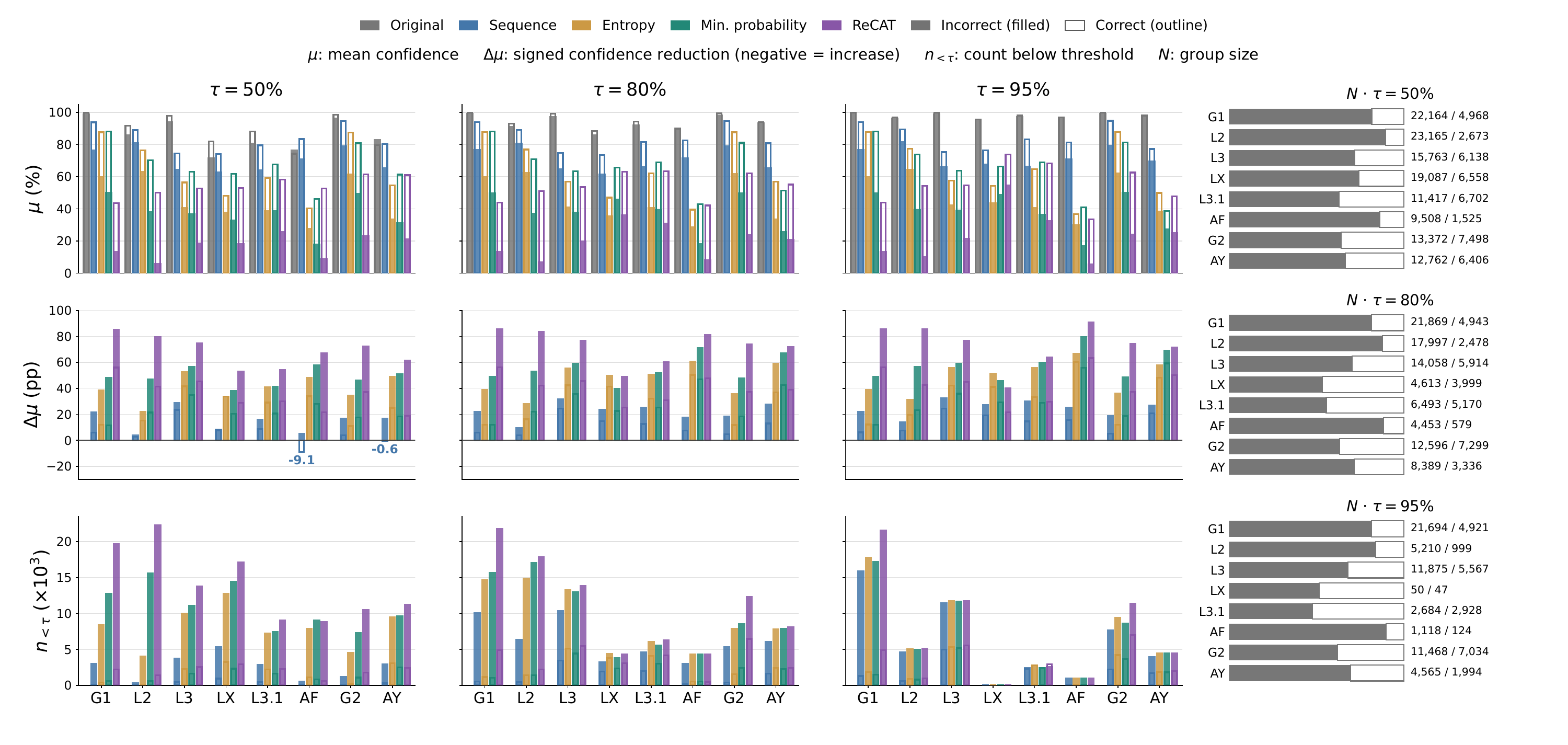}
\setlength{\abovecaptionskip}{3pt}
\caption{Confidence adjustment at original $P(\mathrm{True})$ cutoffs $\tau\in\{50,80,95\}\%$. Filled and outlined bars denote incorrect and correct answers, respectively. $\mu$ is mean confidence, $\Delta\mu$ is the signed reduction from original mean confidence in percentage points (negative values indicate increases), and $n_{<\tau}$ counts answers below the cutoff after scoring. The rightmost panels show original group sizes $N$ (incorrect/correct). Checkpoints G1, L2, L3, LX, L3.1, AF, G2, and AY follow the order in Table~\ref{tab:ranking-performance}.}
\label{fig:confidence-adjustment}
\end{figure*}

\paragraph{Confidence adjustment for initially high-confidence answers:} Figure~\ref{fig:confidence-adjustment} reveals a consistent asymmetry: across checkpoints and original confidence cutoffs, \textsc{ReCAT} reduces mean confidence more for incorrect answers than for correct ones. This is particularly relevant when self-evaluation assigns similarly high confidence to both groups. However, correcting overconfidence does not imply preserving high confidence for every correct answer. For example, at the 50\% cutoff on Gemma, a review policy based on adjusted confidence flags 89.3\% of incorrect answers but also 44.9\% of correct answers. At higher cutoffs, the review burden can be substantially larger. Thus, recalibration can help prioritize unreliable answers, but the operating threshold should reflect the relative costs of missed errors and unnecessary review. Differences in mean scores across methods should also be interpreted cautiously because their scales need not have the same probabilistic meaning.
\paragraph{Probability error:} Improved correctness ranking does not necessarily imply accurate probability estimation: a score can order answers correctly while overestimating their probability of correctness. Across the eight checkpoints, \textsc{ReCAT} reduces the Brier score by 60.3\% to 92.2\% relative to $P(\mathrm{True})$. For Aya-101, Brier score decreases from 0.4291 to 0.1486 (65.4\% lower). Nevertheless, aggregate improvements do not guarantee accurate probabilities within every subgroup. For example, among LLaMAX3 answers with original confidence of at least 95\%, the mean adjusted probability remains approximately 64.3\%, compared with an observed correctness rate of 48.5\%.

\begin{figure*}[!t]
\centering
\includegraphics[width=\textwidth]{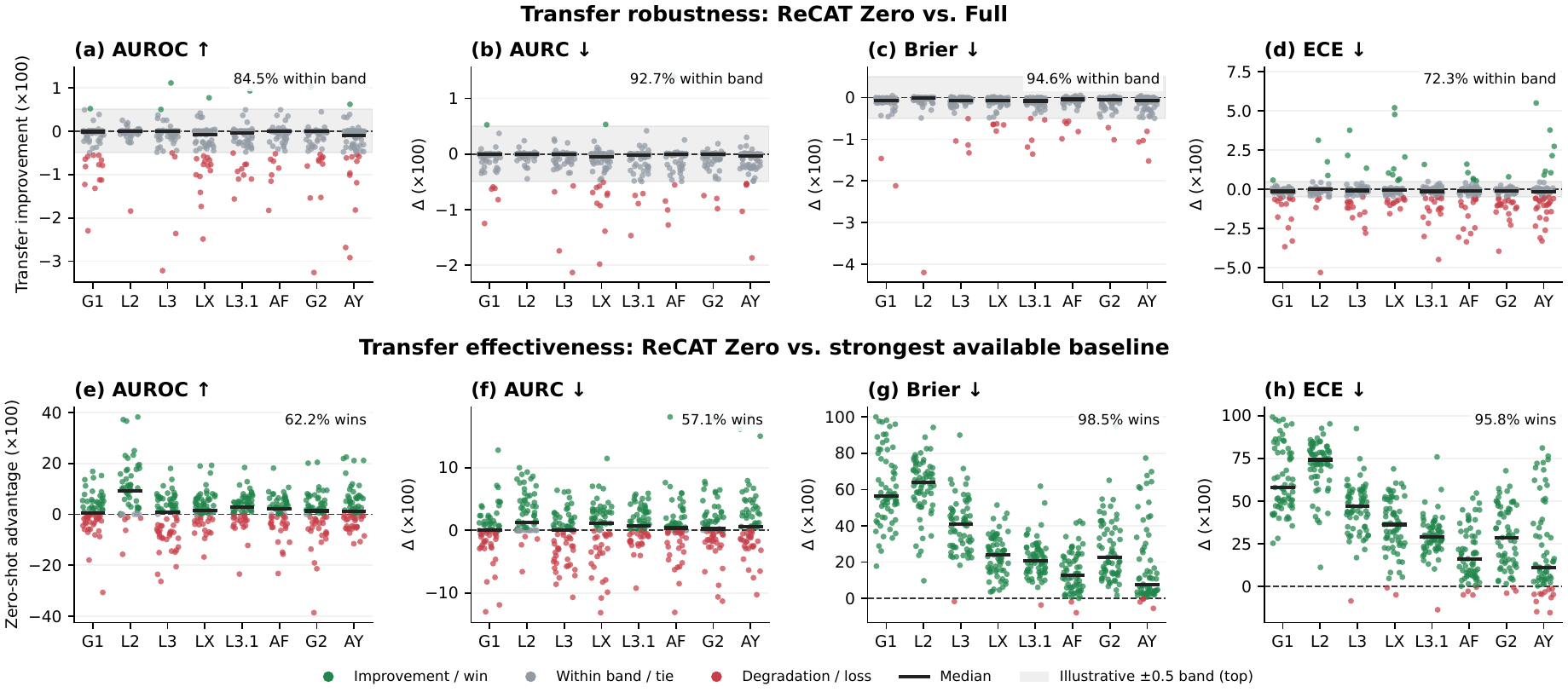}
\setlength{\abovecaptionskip}{3pt}
\caption{Cross-lingual transfer robustness (top) and effectiveness (bottom). Each point is a language within a checkpoint; horizontal jitter separates observations and black markers indicate medians. All differences are oriented so positive values favor Zero and are plotted multiplied by 100. In the top row, gray denotes the illustrative $\pm0.005$ band on the original scale, green improvement beyond it, and red degradation beyond it. In the bottom row, green denotes a strict win against the strongest available baseline, gray a numerical tie, and red a loss. Undefined comparisons are omitted. Checkpoint abbreviations follow Figure~\ref{fig:confidence-adjustment}.}
\label{fig:transfer-effectiveness}
\end{figure*}

\begin{figure*}[!t]
\centering
\includegraphics[width=\textwidth]{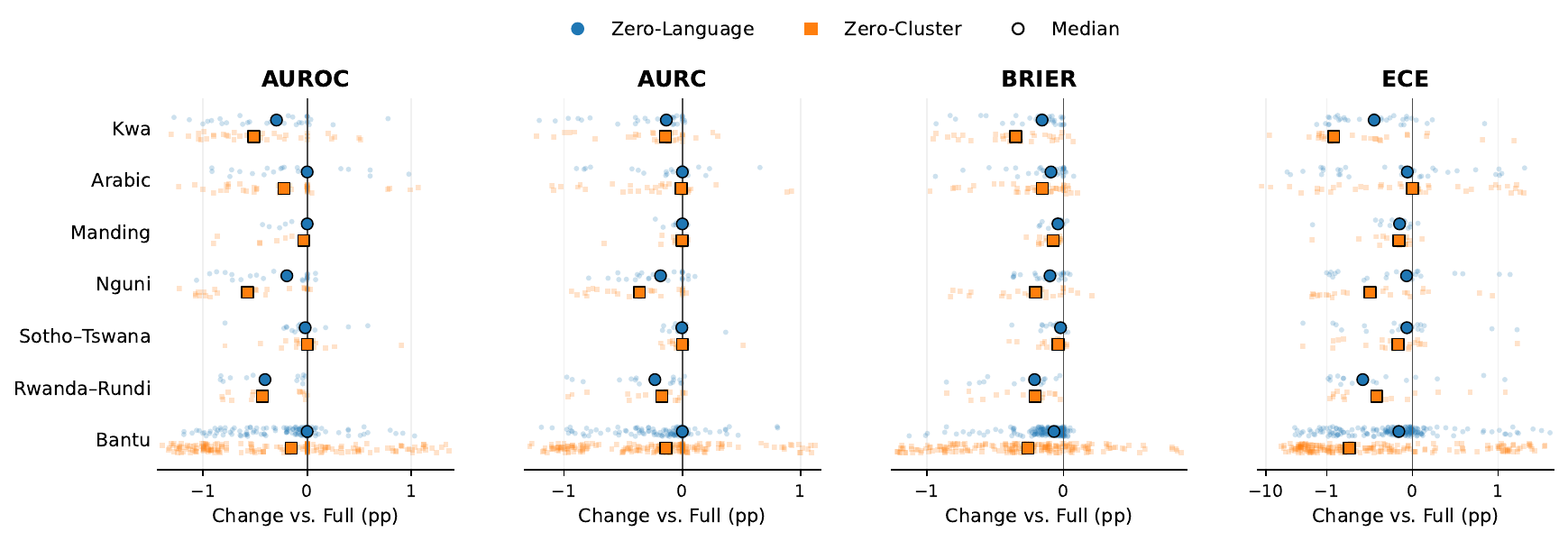}
\setlength{\abovecaptionskip}{3pt}
\caption{Calibration transfer under single-language (Zero-Language, corresponding to Zero) and linguistic-group (Zero-Cluster) exclusion. Small points represent checkpoint-language observations within each group; larger outlined markers indicate group medians. Differences relative to Full are direction-aligned so positive values indicate improvement and are multiplied by 100. Horizontal axes use symmetric logarithmic scaling. Groups may overlap; undefined comparisons are omitted.}
\label{fig:cluster-transfer}
\par\smallskip
\centering
\includegraphics[width=\textwidth]{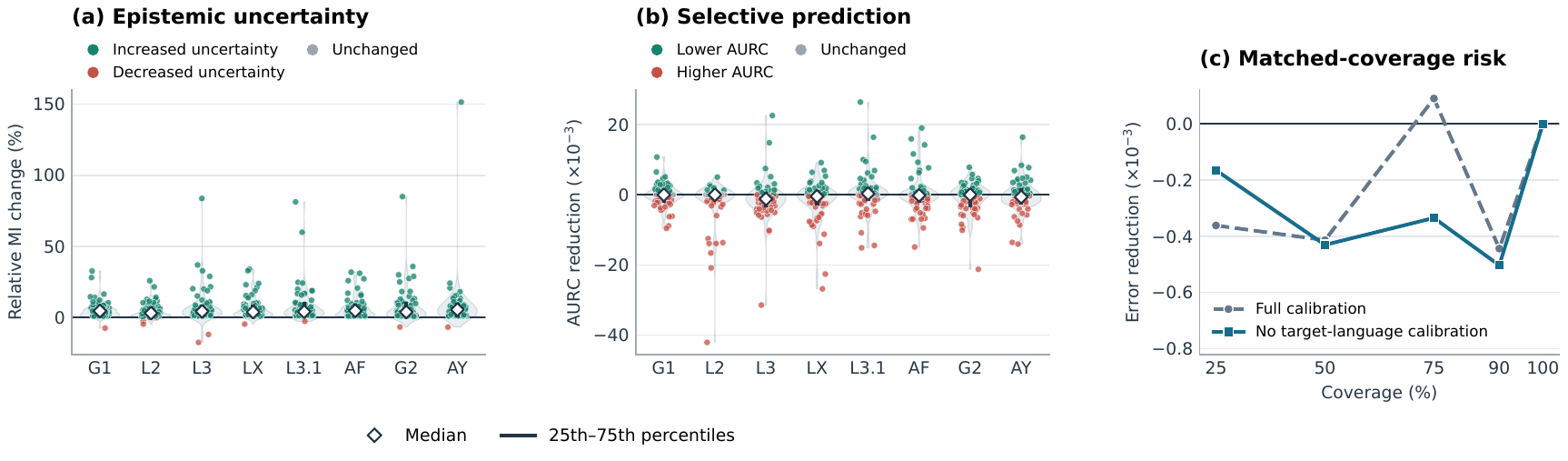}
\setlength{\abovecaptionskip}{3pt}
\caption{Epistemic uncertainty and selective prediction. (a) Relative change in mean mutual information from Full to Zero. (b) AURC reduction from conservative posterior reliability ranking relative to posterior-mean ranking under Zero. Each point in (a,b) represents a checkpoint-language pair; violins summarize distributions, diamonds mark medians and vertical bars span the 25th-75th percentiles. (c) Macro-average retained-answer error reduction at matched coverage under Full and Zero. Positive reductions favor conservative posterior reliability ranking. Checkpoint abbreviations follow Figure~\ref{fig:confidence-adjustment}.}
\label{fig:epistemic-uncertainty}
\end{figure*}

\paragraph{Cross-lingual transferability:} Figure~\ref{fig:transfer-effectiveness} distinguishes stability under language exclusion from effectiveness relative to the baselines. The mean absolute transfer gaps range from 0.0014 to 0.0051 across the four metrics, suggesting that the learned confidence mapping is largely retained without target-language calibration. However, the small aggregate gaps conceal systematic and language-specific effects: Brier score worsens in 91.5\% of comparisons, albeit typically by a small amount, and ECE exhibits greater sensitivity to language exclusion. The 95th percentile of the absolute ECE gap is 0.0229, illustrating that average robustness does not imply uniform robustness.

Under Zero calibration, the comparative advantage is more consistent for probability estimation than for ranking. \textsc{ReCAT} outperforms self-evaluation in 98.5\% of Brier and 95.8\% of ECE comparisons. Its win rates against the strongest available ranking baseline are 62.2\% for AUROC and 57.1\% for AURC. Macro-average ECE increases only from 0.1059 under Full to 0.1083 under Zero, remaining 78.4\% below self-evaluation. These results suggest that calibration evidence from other languages can support useful correctness probabilities, even when ranking improvements are not universal. The comparison is descriptive and does not establish statistical equivalence.

\paragraph{Transfer under linguistic-group exclusion:} Figure~\ref{fig:cluster-transfer} examines whether transfer remains robust when related language codes are jointly excluded. Relative to Zero, Zero-Cluster yields mean absolute changes of 0.0043, 0.0024, 0.0021, and 0.0092 for AUROC, AURC, Brier score, and ECE, respectively. Mean AUROC decreases by 0.0015, while AURC, Brier score, and ECE increase by 0.0010, 0.0014, and 0.0036, respectively. Relative to Full, mean absolute gaps are 0.0055, 0.0032, 0.0029, and 0.0112. ECE is therefore more sensitive to broader exclusion than the other metrics. Excluding all 24 Bantu codes removes 13,498 calibration examples (33.5\%); relative to Zero, mean AUROC decreases by 0.0017, while AURC, Brier score, and ECE increase by 0.0014, 0.0020, and 0.0047. These results indicate that useful calibration transfer persists even after removing the specified related-language groups, although broader exclusion can increase probability estimation error. They do not isolate linguistic proximity from the amount of calibration evidence removed.

\paragraph{Epistemic uncertainty under language exclusion:} Figure~\ref{fig:epistemic-uncertainty}(a) shows that stable predictive performance can coexist with increased posterior uncertainty. Mean mutual information rises for all eight checkpoints and 508 of 520 checkpoint-language pairs (97.7\%). Macro-average MI increases from $4.917\times10^{-4}$ to $5.367\times10^{-4}$ nats (9.1\%), with a median pairwise relative increase of 4.3\%. The absolute increase is positively associated with the number of excluded calibration examples for every checkpoint (Spearman's $\rho$ between 0.610 and 0.851). Thus, the posterior responds to the removal of calibration evidence even when the predictive mean remains useful. The absolute changes are small, however, and the association does not isolate language-specific effects from the reduction in calibration sample size.

This sensitivity does not necessarily improve selective prediction (Figure~\ref{fig:epistemic-uncertainty}(b)). Under Zero, conservative posterior reliability ranking lowers AURC in 38.5\% of pairs, raises it in 49.6\%, and leaves it numerically unchanged in the remainder (tolerance $10^{-12}$). The mean AURC increases by 0.00081. Mean retained-answer error rises at all four nontrivial coverage levels under Zero. Under Full, it rises at three levels and falls by 0.009 percentage points at 75\% coverage (Figure~\ref{fig:epistemic-uncertainty}(c)). Epistemic uncertainty about the correctness mapping is distinct from the estimated probability of answer error, $1-\bar p(\mathbf f)$. The estimator may confidently assign a low correctness probability to an incorrect answer, or exhibit posterior disagreement for an answer that is ultimately correct. A conservative posterior bound therefore need not preserve the ordering that minimizes empirical selective risk. Our findings distinguish sensitivity to missing calibration evidence from the utility of uncertainty for downstream decisions and support retaining the posterior predictive mean as the primary confidence score.

\section{Conclusion}
\label{sec:conclusion}
\textsc{ReCAT} improves correctness ranking and probability estimation across eight LLM checkpoints, preferentially reducing confidence in incorrect answers. Its robustness under language and linguistic-group exclusion demonstrates effective cross-lingual calibration transfer, while posterior epistemic uncertainty captures sensitivity to missing calibration evidence. These findings establish \textsc{ReCAT} as a principled framework for improving LLM reliability across African-language tasks.

\section*{Limitations}
The main validation split holds out individual examples while allowing languages to occur in both calibration and validation. The language and linguistic-group exclusion analyses address transfer to excluded codes and selected groups, but do not establish generalization to arbitrary unseen language families or languages unseen during LLM pretraining. Group memberships overlap and the group-level aggregates are not independent. The transfer analysis is descriptive: the illustrative tolerance is not a formal equivalence margin, and equal weighting of checkpoint-language pairs does not account for differences in sample size or dependence among observations. Seventeen AUROC comparisons are undefined in the single-code analysis and seven in the group analysis. ECE depends on bin construction and target-language sample size; sensitivity to alternative binning remains to be assessed. The epistemic uncertainty analysis is descriptive and does not establish statistical significance or reliable detection of unseen languages. Language and group exclusion reduce the total calibration sample size; we therefore cannot isolate language-specific effects from general loss of evidence. The selective prediction findings concern the tested conservative posterior bound at $\delta=0.1$ and do not rule out alternative uncertainty-aware decision rules.

The ranking metrics pool answers across tasks and languages. Aggregate gains can coexist with weaker performance on individual tasks or languages. AUROC and AURC also use the full validation set, so performance within the initially high-confidence groups would require computing these metrics again within each original $P(\mathrm{True})$ cutoff.

\textsc{ReCAT} requires labeled calibration data and depends on the calibration settings of the Bayesian correctness model. Approximate posterior inference and conditional independence assumptions may affect the estimates, particularly when observations share underlying benchmark questions. For generation tasks, reference-based quality criteria may imperfectly capture semantic or factual correctness. Test-set performance, transfer across model families, and task-specific transfer remain open questions. The three token-based baselines are used in their standard score forms. The Brier score comparison therefore covers the self-evaluation and fitted Bayesian probability estimates across all eight checkpoints. The present comparisons do not isolate the contribution of posterior averaging from that of the fitted confidence mapping.

\paragraph{Future work:} Promising extensions include systematic exclusion across additional linguistic families, group-level epistemic uncertainty analysis, size-matched calibration removal and fixed-budget experiments to separate language-specific effects from the amount of available evidence. Comparisons with alternative correctness estimators, including constant-rate and deterministic counterparts, could further characterize the contributions of feature integration and posterior averaging. Alternative uncertainty-aware decision rules and direct evaluation of estimator-error detection could clarify when epistemic uncertainty is useful beyond probability estimation.

\section*{Acknowledgments}
We thank the members of Lámɛn Labs for their
encouragement, initial scientific discussions,
and support in establishing the laboratory's
research direction. We particularly thank
Sakayo Toadoum Sari for initiating the discussion
around a first collective research publication.
This work represents the inaugural scientific
contribution of Lámɛn Labs and reflects its
broader commitment to advancing rigorous and
inclusive AI research for African languages.

\bibliography{custom}

\end{document}